\documentclass[letterpaper, 10pt, conference]{ieeeconf}
\IEEEoverridecommandlockouts

\usepackage{graphicx}
\usepackage{amsmath,amssymb}
\usepackage{booktabs}
\usepackage{multirow}
\usepackage{bm}
\usepackage{siunitx}
\usepackage[colorlinks=true,citecolor=black,linkcolor=black,urlcolor=black]{hyperref}
\makeatletter
\def\@citex[#1]#2{\leavevmode
  \let\@citea\@empty
  \@cite{\@for\@citeb:=#2\do
    {\@citea\def\@citea{], [}%
     \edef\@citeb{\expandafter\@firstofone\@citeb\@empty}%
     \if@filesw\immediate\write\@auxout{\string\citation{\@citeb}}\fi
     \@ifundefined{b@\@citeb}{\hbox{\reset@font\bfseries ?}%
       \G@refundefinedtrue
       \@latex@warning
         {Citation `\@citeb' on page \thepage \space undefined}}%
       {\hbox{\hyper@natlinkstart{\@citeb}\csname b@\@citeb\endcsname\hyper@natlinkend}}}}{#1}}
\makeatother

\usepackage{xcolor}

\title{\LARGE \bf
Training-Free Open-Vocabulary Dense Mapping\\ with Exchanged Semantic--Geometric Proposal--Verification}

\author{Siqi Tan, Jan Quenzel, Benjamin Aaron Snowdon, Yuhao Zhang,\\Dongjiao He, Daniele De Martini and Maurice Fallon
\thanks{The authors are with the Oxford Robotics Institute, University of Oxford. Email: {\tt\small kevintan@robots.ox.ac.uk}.
This project has been partly funded by the UKRI Project Mobile Robotic Inspector (EP/Z531212/1) and the NIHR project CAT\&MAUS NIHR208521. For the purpose of open access, the authors have applied a Creative Commons Attribution (CC BY) license to any Accepted Manuscript version arising.}
}

\begin{document}
\bstctlcite{IEEEexample:BSTcontrol}
\makeatletter  
\IEEEaftertitletext{%
\begin{center}
\vspace{-5pt}
    \centering
    \includegraphics[width=\textwidth]{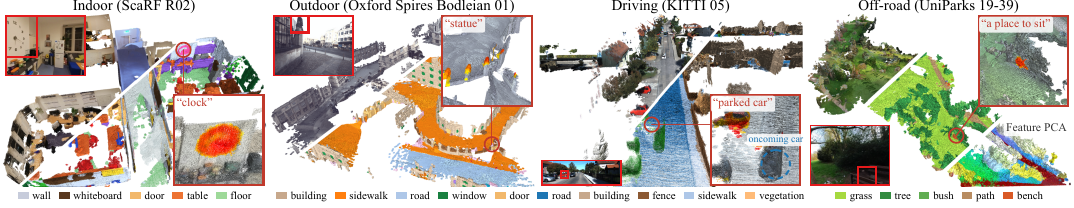}
    \vspace{-21pt}
    \refstepcounter{figure}\label{fig:teaser}\@makecaption{\fnum@figure}{
\textbf{SAGE-Map Creates Open-Vocabulary Dense Semantic Map for Large-Scale Structured and Unstructured Environments.} The main panels show the fused RGB and semantic maps. The thumbnails show an input frame with the queried object marked for reference. The insets show the map response to a free-form query. Queries include small, dark, and abstract targets, localized across the full map and highlighted in the insets.}
\end{center}
}
\makeatother
\maketitle
\thispagestyle{empty}
\pagestyle{empty}

\begin{abstract}
Large-scale dense metric 3D semantic mapping requires accurate geometry and generalizable semantics, which are difficult to achieve simultaneously with a single model or objective.
Existing approaches either tightly couple semantics and geometry, compromising geometric accuracy and long-sequence scalability, or keep them separate, limiting information exchange.
In this work, we propose SAGE-Map, a training-free, decoupled system for open-vocabulary mapping with controlled Semantic And Geometric Exchanges.
In our system, SLAM provides metric poses and multi-view depth recovers dense geometry, with vision--language features fused into a semantic voxel map.
To exchange information between decoupled stages, we introduce a proposal--verification mechanism: pose and depth priors generate correspondences filtered by semantic similarity for depth-scale correction, while semantic similarity ranking proposes revisits for geometric verification in loop closure.
These exchanges recover depth accuracy under pose drift on TartanAir and halve the trajectory error on EuRoC-MH.
For evaluation, we factor completion-aware IoU into labeling, coverage, and placement. On indoor and outdoor benchmarks, our system matches or surpasses recent methods in 3D semantic map quality.
We further share our parkland dataset with accurate trajectories, semantic labels, and point clouds, and deploy it on an embedded device.

Homepage: \url{https://ori-drs.github.io/SAGE-Map}
\end{abstract}

\section{Introduction}
A large-scale 3D semantic map can enable a robot to find ``a place to sit'' or navigate to ``a parked car'' (Fig.~\ref{fig:teaser}). Such capabilities require accurate metric geometry to locate and reach objects over long trajectories, together with generalizable semantics to understand open-ended queries. This can be achieved by augmenting 3D reconstructions with vision--language features~\cite{dinov2,clip}, which align images with text for open-vocabulary semantics without task-specific training.

A key design question is how semantic representations should interact with geometric estimation, as this affects map accuracy, generality, and scalability.
One approach is to tightly couple semantics and geometry by incorporating learned features directly into pose estimation~\cite{vso,quorum}. While a unified objective is attractive, learned feature errors can degrade pose estimation, upgrading geometric or semantic modules becomes harder, and back-end complexity grows with sequence length.

\begin{figure*}[t]
  \centering
  \includegraphics[width=\textwidth]{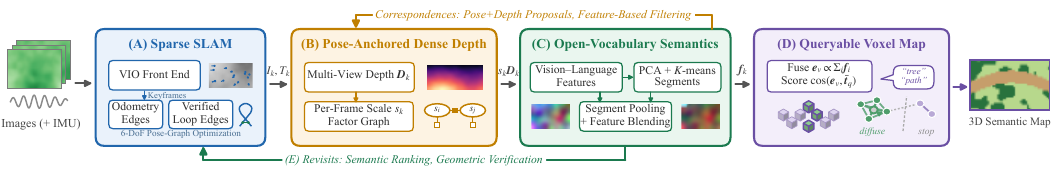}
  \vspace{-1.8em}
  \caption{\textbf{System Overview.} Panel letters match sections in Sec.~\ref{sec:system}. Sparse SLAM (A), dense depth (B), and a generalizable backbone for open-vocabulary encoding (C) produce a queryable voxel map (D), whose scores are diffused over a feature-gated voxel graph (right). Cross-stage information is exchanged through proposal and verification: anchored correspondences (orange arrow) correct depth scales, while rank-gated revisits (E) update the pose graph.}
  \label{fig:system}
  \vspace{-1.2em}
\end{figure*}

Decoupled approaches instead attach semantic representations to independently obtained geometry~\cite{kimera,conceptfusion,openscene,otas}. This allows each stage to use accurate, generalizable models and scale independently, but information flows largely from geometry to semantics. Geometric estimation therefore rarely benefits from semantic cues when its own measurements become unreliable: detector matching can fail under snow or repetitive foliage, while appearance-based place recognition may confuse revisits with perceptual aliasing.

In this work, we propose SAGE-Map, a training-free system that retains the benefits of decoupled mapping while introducing controlled Semantic And Geometric Exchanges. We combine mature geometric estimation with generalizable foundation models, and exchange information through a \textit{proposal--verification} mechanism rather than coupling the estimators. Pose and depth priors generate pixel correspondences filtered by semantic similarity for depth-scale correction. In the reverse direction, semantic similarity ranking proposes revisits for geometric verification in loop closure. For coherent 3D semantics from a single backbone pass, we blend segment-pooled and per-pixel features before voxel fusion and apply a lightweight post-processing step, preserving both region-level consensus and fine object boundaries.

A further challenge arises during evaluation. Scoring only reconstructed geometry ignores missing regions and favors incomplete maps that reconstruct easier parts of the scene. We therefore adopt completion-aware IoU and factor this metric into labeling, coverage, and placement terms to distinguish semantic quality from reconstruction completeness and accuracy.
In summary, our contributions include:
\begin{itemize}
  \item A training-free open-vocabulary dense mapping system that combines accurate geometric estimation with generalizable foundation models, supports long sequences, and improves 3D semantic maps.
  \item An exchange mechanism that uses semantic similarity to filter geometry-derived correspondences for depth-scale correction and to propose revisits for geometric verification in loop closure.
  \item A completion-aware IoU for 3D semantic map quality, factored into labeling, coverage, and placement terms to identify distinct sources of error.
  \item A high-quality parkland dataset with accurate trajectories, semantic labels, and point clouds for evaluating dense semantic mapping in unstructured environments.
\end{itemize}
We evaluate the system on indoor and outdoor
datasets and deploy it on an embedded device, demonstrating the practical suitability of decoupled composition for long-horizon open-vocabulary 3D mapping.

\section{Related Work}

\noindent\textbf{Semantic Representations for 3D Maps.}
Early works fuse closed-set semantic labels into 3D maps~\cite{semanticfusion,kimera}. Open-vocabulary methods instead use vision--language features through 3D distillation~\cite{openscene}, fitting per-scene language fields~\cite{lerf,langsplat,opengaussian,lesv}, or training language decoders~\cite{4dlangvggt,onlinex}. Training-free systems fuse generalizable features per pixel~\cite{rayfronts,radseg}, preserving boundaries but not cross-view consistency, or pool them over mask-model regions~\cite{conceptfusion,openfusion,plaf,resireg,ovoslam} or clustered regions~\cite{otas}, improving segment coherence at the cost of fine structure. We retain pretrained features and cluster them without an additional mask model~\cite{sam,seem}, then blend region-level and per-pixel features to preserve coherence and fine structure.

\noindent\textbf{Geometry Sources for Semantic Maps.}
Some methods assume posed RGB-D observations~\cite{conceptfusion,openfusion,rayfronts} or given 3D reconstructions~\cite{openscene,otas}, leaving geometry itself unresolved for real-world operation. Others obtain geometry from SLAM~\cite{semanticfusion,kimera,ovoslam}, often relying on depth sensing for dense reconstruction. Recent learning-based methods recover dense geometry without depth sensors~\cite{solv3r,lingbot2,vggtlongpp,metrictrail,quorum}, but can suffer from pose errors, inconsistent depth scale, or high computational cost. We combine mature SLAM with a depth foundation model for accurate, generalizable, and scalable dense geometry, with semantic--geometric exchange further improving geometric estimation.

\noindent\textbf{Semantics in Geometric Estimation.}
Tightly coupled semantic mapping methods incorporate learned features directly into pose estimation, e.g., through semantic reprojection errors~\cite{vso} or embedding residuals in dense bundle adjustment~\cite{quorum}, risking pose degradation from feature errors and increased computation. Loop closure can correct trajectory errors, but reconstruction pipelines~\cite{metrictrail} often use separate learned descriptors~\cite{salad}, requiring additional forward passes, or use retrieval matches without geometric verification~\cite{quorum}. We instead decouple pose estimation from semantic processing while reusing semantic features through proposal and verification for depth-scale correction and loop closure.

\section{System}
\label{sec:system}

\subsection{From Sensor Measurements to Metric Poses}
Fig.~\ref{fig:system} outlines SAGE-Map. Its geometric front end estimates metric camera poses $\bm{T}_k$, selects keyframes $\bm{I}_k$, and incorporates verified loop constraints into a keyframe pose graph. We use OpenVINS~\cite{openvins} for visual--inertial odometry, with metric scale observable through the IMU, as through a calibrated stereo baseline in ORB-SLAM3~\cite{orbslam3}. Local scale therefore remains close to its true value, leaving position and yaw drift as the dominant residual errors.

\subsection{From Poses to Metric Dense Geometry}
\label{sec:scarf}
Keyframes are grouped into submaps and processed by a generalizable multi-view network, Depth Anything 3 (DA3)~\cite{da3}, to predict depth maps $\bm{D}_k$, where $d_k(\bm{p})$ denotes the depth at pixel $\bm{p}$ in frame $k$.
Their per-frame scales can be inconsistent across keyframes, so we anchor the depths to the metric poses and use ScaRF-SLAM~\cite{scarf} to correct them through factor-graph optimization~\cite{gtsam}. The variables are per-frame scales $s_k$, and the factors encode constraints from pixel correspondences between neighboring frames.

For a correspondence $(\bm{p},\bm{p}')$ between frames $i$ and $j$, the two back-projections should represent the same world point:
\begin{equation}
\bm{r}_{ij} = \bm{T}_i\,\pi^{-1}(\bm{p},\,s_i d_i(\bm{p})) - \bm{T}_j\,\pi^{-1}(\bm{p}',\,s_j d_j(\bm{p}')),
\label{eq:scale}
\end{equation}
which is linear in the two scale variables because the poses are fixed. Unit-scale priors on all variables and a tight prior on one anchor frame complete the graph. The objective minimizes $\sum \rho(\|\bm{r}_{ij}\|) + \lambda\sum_k (s_k-1)^2$ under a Huber kernel $\rho$~\cite{huber}.
Anchoring the depth to the poses transfers the front-end's metric scale to the reconstruction.

\begin{figure}[t]
  \centering
  \includegraphics[width=\columnwidth]{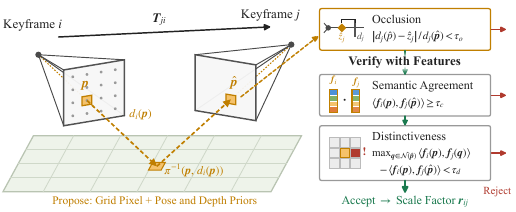}
  \vspace{-1.8em}
  \caption{\textbf{Detector-Free Correspondences for Depth-Scale Correction.} Grid pixels projected with pose and depth priors form candidate matches, which are verified with semantic features before scale correction.}
  \label{fig:semmatch}
  \vspace{-1.2em}
\end{figure}

Correspondences come from two sources. A detector-based matcher~\cite{superpoint,lightglue} provides conventional matches, while the first geometry--semantic exchange (Fig.~\ref{fig:semmatch}) adds candidates when detector matches are sparse. A uniform pixel grid is reprojected using pose and depth priors:
\begin{equation}
\hat{\bm{p}} = \pi\big(\bm{T}_{ji}\,\pi^{-1}(\bm{p},\,d_i(\bm{p}))\big),
\label{eq:anchor}
\end{equation}
producing detector-free correspondence proposals, with semantic features used only for verification.

Each proposal passes three gates: \emph{1) Occlusion},
\begin{equation}
|d_j(\hat{\bm{p}})-\hat z_j|/d_j(\hat{\bm{p}})<\tau_o,
\end{equation}
where $\hat z_j$ is the propagated depth; \emph{2) Semantic Agreement}, 
\begin{equation}
\langle\bm{f}_i(\bm{p}),\bm{f}_j(\hat{\bm{p}})\rangle\ge\tau_c,
\end{equation}
for semantic features $\bm{f}$; and \emph{3) Distinctiveness},
\begin{equation}
\max_{\bm{q}\in\mathcal{N}(\hat{\bm{p}})}\langle\bm{f}_i(\bm{p}),\bm{f}_j(\bm{q})\rangle-\langle\bm{f}_i(\bm{p}),\bm{f}_j(\hat{\bm{p}})\rangle<\tau_d,
\end{equation}
where $\mathcal{N}(\hat{\bm{p}})$ is a feature-cell window around $\hat{\bm{p}}$. A proposal is thus rejected rather than relocated when a nearby location matches clearly better.  
Accepted proposals enter~\eqref{eq:scale} only for frame pairs with fewer than a minimum number of detector matches, with their number capped per pair. At this point, every keyframe has dense depth anchored to the metric poses, with correspondences available even where texture is scarce.

\subsection{From Keyframes to Pixel-Level Semantics}
\label{sec:sem}
For each keyframe, we compute patch features using RADSeg's training-free encoder~\cite{radseg}, which combines a generalizable C-RADIO backbone~\cite{radio} with self-correlating re-attention, global aggregation, and a SigLIP2~\cite{siglip2} language adapter. We replace sliding-window inference with a single full-image pass for efficiency without sacrificing accuracy. Following OTAS~\cite{otas}, we apply PCA and $K$-means to partition the features into segments, then pool the language-aligned features within each segment to suppress patch-level noise. Because segment averaging can remove fine structure, we blend each pixel feature with its segment mean:
\begin{equation}
\bm{f} = \mathrm{normalize}\big((1-\beta)\,\bar{\bm{f}}_{\mathrm{seg}} + \beta\,\bm{f}_{\mathrm{pix}}\big),
\label{eq:blend}
\end{equation}
retaining segment coherence while preserving fine structure for 3D fusion. Pixels within a segment therefore contribute a shared semantic component, allowing voxel fusion to reinforce segment consensus while respecting object boundaries.
Each keyframe now carries segment-coherent, language-aligned features on a shared grid, ready for voxel fusion.

\subsection{Fusion into a Queryable Voxel Map}
\label{sec:fusion}
Pixels on the shared feature grid are back-projected using $s_k\bm{D}_k$ and $\bm{T}_k$ and accumulated into voxels.
Then we average and normalize each voxel's observed embeddings, $\bm{e}_v = \sum_{i\in v}\bm{f}_i / \lVert\sum_{i\in v}\bm{f}_i\rVert$, with its direction reflecting semantic consensus across observations.

For a text query $q$, we average its unit-normalized embeddings across the standard 80 prompt templates~\cite{clip}, $\bar{\bm{t}}_q = \tfrac{1}{80}\sum_m E_{\text{text}}(\text{template}_m(q))$.
Template averaging better matches the richer textual inputs seen by the text encoder and reduces query-dependent similarity offsets, enabling a common threshold across queries.  
We then compute voxel-wise cosine similarities to $\bar{\bm{t}}_q$, contrasted against the embedding $\bar{\bm{t}}_{\text{neg}}$ of a generic negative prompt (``thing'') to suppress query-agnostic similarities, and normalize them:
\begin{equation}
a_v = \cos(\bm{e}_v,\bar{\bm{t}}_q) - \cos(\bm{e}_v,\bar{\bm{t}}_{\text{neg}}),\; c_v = \frac{a_v - a_{\min}}{a_{\max} - a_{\min}}.
\label{eq:score}
\end{equation}

Voxels observed from few or poorly registered views may receive outlier scores. We therefore smooth the scalar score field with a two-step lazy random walk over a feature-gated voxel graph. This is a degree-normalized diffusion with unit self-loops, equivalent to an iterated bilateral filter~\cite{tomasi1998bilateral} whose range kernel is embedding similarity.  
Voxels within radius $r$ are connected with weight $w_{ij}=\exp(-(1-\cos(\bm{e}_i,\bm{e}_j))/\tau)$, forming a symmetric weight matrix $\bm{W}=[w_{ij}]$ with zero diagonal. We stack the scores $c_v$ of a query in $\bm{c}$ and apply two Jacobi iterations,
\begin{equation}
\bm{c}\leftarrow\bm{\Delta}^{-1}(\bm{c}+\bm{W}\bm{c}),\qquad \bm{\Delta}=\bm{I}+\mathrm{diag}(\bm{W}\bm{1}),
\label{eq:smooth}
\end{equation}
which replace each score with a weighted neighborhood average. Cross-boundary edges weaken as fused embeddings differ across objects, so consensus propagates primarily within objects. The graph is built once during voxelization, and diffusion modifies only query scores, leaving stored embeddings unchanged. The resulting map supports varying open-vocabulary queries with spatially coherent responses.

\begin{figure}[t]
  \centering
  \includegraphics[width=\columnwidth]{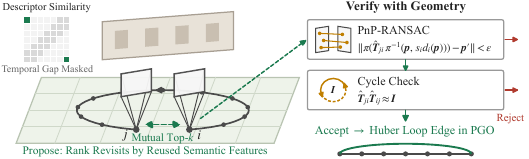}
  \vspace{-1.8em}
  \caption{\textbf{Loop Closure from Reused Semantic Features.} Mutually top-ranked keyframe pairs become loop candidates, which are verified by PnP-RANSAC using corrected depth before entering the pose graph.}
  \label{fig:semloop}
  \vspace{-1.2em}
\end{figure}

\subsection{Loop Closure Using the Map's Features}
\label{sec:method-loop}
SAGE-Map's second semantic--geometric exchange feeds information \textit{from the map back to pose estimation}, as shown in Fig.~\ref{fig:semloop}. For each keyframe, we reuse the mean of the backbone patch features as a descriptor $\bm{g}_i$, requiring no additional network or forward pass.
In self-similar environments, absolute similarity cannot reliably distinguish revisits from perceptual aliasing, making a fixed threshold unreliable. We instead use mutual rank. Let $\mathcal{R}_k(i)$ be the $k$ keyframes most similar to frame $i$ among those more than $\tau_t$ apart in time:
\vspace{-0.4em}
\begin{equation}
\mathcal{R}_k(i)=\operatorname*{top\text{-}\mathit{k}}_{l:\,|t_i-t_l|>\tau_t}\bm{g}_i^{\!\top}\bm{g}_l.
\label{eq:rank}
\end{equation}
A pair $(i,j)$ is proposed only if each frame ranks among the other's top $k$, i.e., $j\in\mathcal{R}_k(i)$ and $i\in\mathcal{R}_k(j)$. This does not require pose prior and works under trajectory drift.

Each proposal is then verified geometrically. We reuse SuperPoint~\cite{superpoint} keypoints from the mapping front end, match them between the two keyframes, and lift them to 3D using corrected depth (Sec.~\ref{sec:scarf}) or stereo depth when a second camera is available. PnP-RANSAC~\cite{pnp,ransac} estimates the relative pose in both directions, accepting proposals with sufficient inliers in both estimates and cycle consistency, $\hat{\bm{T}}_{ji}\hat{\bm{T}}_{ij}\approx\bm{I}$. Failed proposals are retried once on adjacent keyframes. Accepted loops enter a 6-DoF pose graph with odometry and Huber-robust~\cite{huber} loop edges. Following 2GO~\cite{2go}, keyframe pairs close along the corrected trajectory but temporally separated by more than $\tau_t$ undergo the same verification and are kept if consistent with that trajectory.

Together, the proposal--verification mechanism provides bidirectional semantic--geometric interaction while keeping the estimators decoupled.

\begin{figure}
    \centering
    \includegraphics[width=\columnwidth]{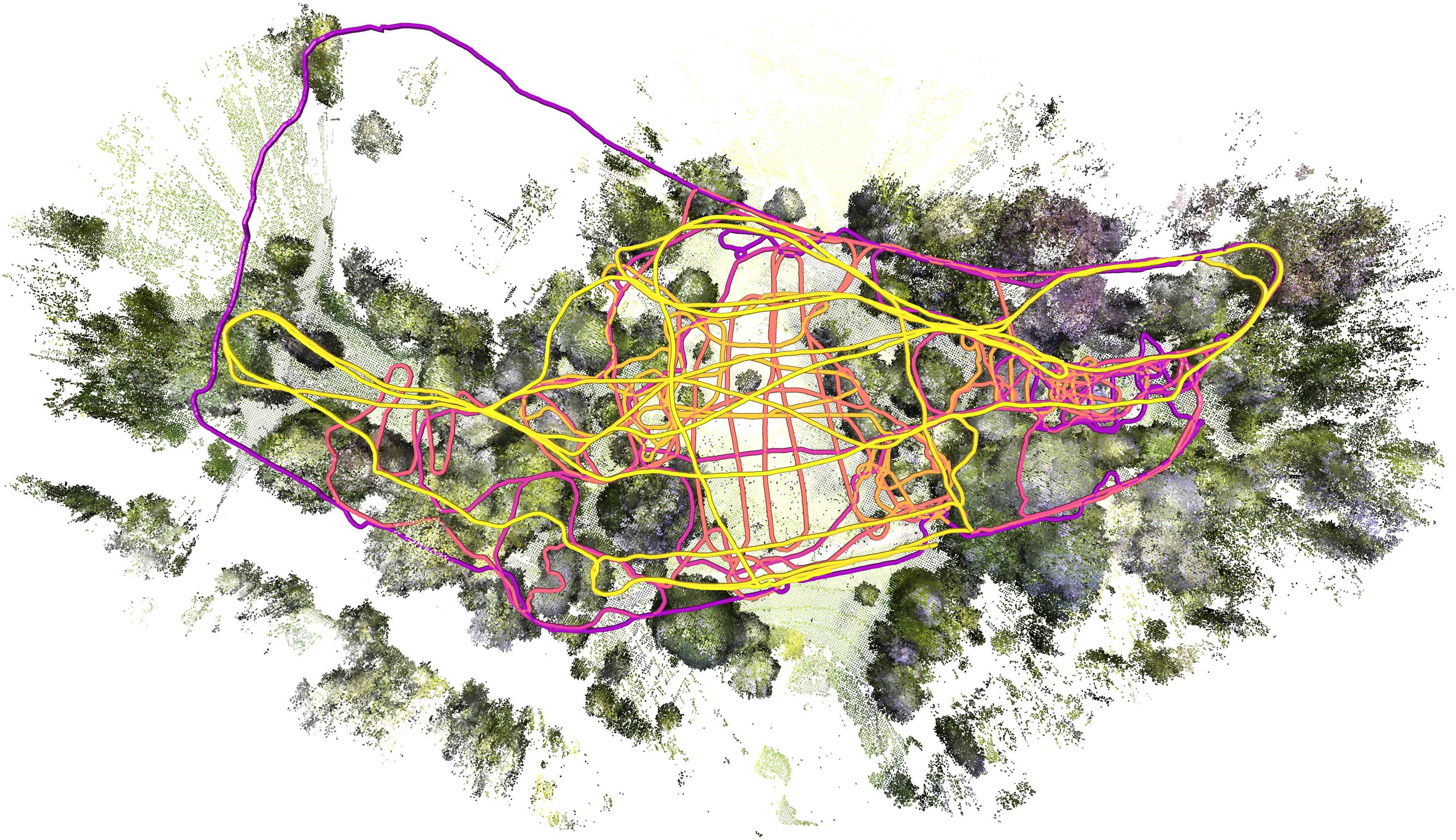}
    \vspace{-2.4em}
    \caption{\textbf{Top-Down View of the TLS Cloud and Trajectories in the UniParks Dataset.} Trajectories from the same session share the same color.}
    \label{fig:unipark}
    \vspace{-1.2em}
\end{figure}

\section{The UniParks Dataset}
As shown in Fig.~\ref{fig:unipark}, we captured an \qtyproduct{80x200}{\metre} area of parkland using a Leica RTC360 Terrestrial Laser Scanner (TLS), Hesai QT64 LiDAR, and an Insta360 ONE RS or X5 camera. Eleven sequences were collected with handheld or quadruped-mounted sensors over three sessions spanning several months, totaling ${\sim}\SI{6}{\kilo\metre}$ with frequent revisits for loop closure.
The manually labeled TLS cloud provides an accurate reference map. To transfer these labels to LiDAR, we generated a keyframe pose graph using VILENS-SLAM~\cite{vilens}, aligned the LiDAR map to TLS using KISS-Matcher~\cite{kissmatcher}, and refined each keyframe registration. Reference trajectories were then optimized using TLS-anchored poses from fine registration and relative odometry constraints between keyframes. Finally, each LiDAR point was assigned the label of its nearest TLS point within \SI{0.5}{\metre}.

\section{Experiments}

In our experimental evaluation, we study three questions:
\emph{Q1: How well does our training-free semantic segmentation pipeline perform?}
\emph{Q2: How does geometry affect 3D semantic map quality?}
\emph{Q3: Do geometry--semantic exchanges improve depth-scale correction and loop closure?}

\subsection*{Q1: Quality of Training-Free Semantic Segmentation}
\label{sec:q1}

\noindent\textbf{Datasets.}
We evaluate indoors on Replica~\cite{replica} and ScanNet~\cite{scannet} (the 19-class NYU40 subset and the ScanNet200~\cite{scannet200} classes, the 20 lowest-numbered validation rooms). We evaluate outdoors on TartanAir vegetation~\cite{tartanair} (4 scenes, 11 trajectories) and two UniParks sequences.

\noindent\textbf{Metrics.}
Segmentation scores depend on how similarities are converted into labels. We therefore use three decision rules to separate cross-class discrimination, fixed-threshold transfer, and per-query ranking quality:

\emph{1) Cross-class argmax} with per-point mIoU/mAcc on ScanNet with 19 and 200 classes, following the protocol of per-scene language fields~\cite{opengaussian,lesv}.

\emph{2) Fixed threshold} with vegetation IoU at $0.5$ on TartanAir for the ablation, fixed across configurations.

\emph{3) Per-class best threshold} uses completion-aware IoU (ComplIoU, \ref{eq:factor}) with per-class min--max scores and label-selected thresholds on Replica, TartanAir vegetation, and UniParks, alongside threshold-free AUC. Reference voxels are those observed by the keyframes' ground-truth depth.

\begin{figure}[t]
  \centering
  \includegraphics[width=\columnwidth]{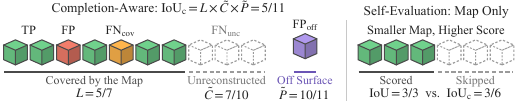}
  \vspace{-1.8em}
  \caption{\textbf{Why 3D Semantic Map Evaluation Requires Completion-Aware IoU.} Evaluating only a method's reconstructed geometry can yield high IoU when the map covers only correctly labeled regions.}
  \label{fig:compliou}
  \vspace{-1.2em}
\end{figure}

\begin{figure*}[ht]
    \centering
    \includegraphics[width=\textwidth]{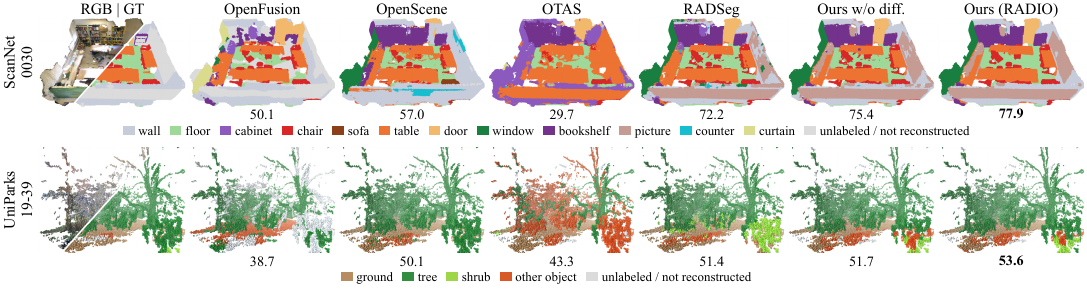}
    \vspace{-1.8em}
    \caption{Q1: \textbf{Qualitative Comparison of 3D Semantic Maps under Ground-Truth Geometry.} Numbers are 19-class mIoU for the ScanNet scene and ComplIoU for the UniParks sequence. For clarity, UniParks is shown as a local map shaded by depth. ``Ours w/o diff.'' ablates query-time diffusion.}
    \label{fig:qual}
    \vspace{-1.2em}
\end{figure*}

\noindent\textbf{Completion-Aware IoU.}
3D semantic maps are usually evaluated only on existing geometry: reconstructed meshes~\cite{openscene}, voxels~\cite{rayfronts,conceptfusion}, or dataset point clouds~\cite{opengaussian,lesv}. This can favor incomplete maps that cover easier parts of the scene (Fig.~\ref{fig:compliou}). We therefore adopt ComplIoU, which evaluates semantic accuracy over reference surface voxels while penalizing unreconstructed regions and misplaced geometry.

Let $S^{*}$ denote ground-truth surface voxels observable from the mapping trajectory, obtained by voxelizing ground-truth keyframe depth or depth-based visibility filtering of a mesh. A voxel in $S^{*}$ is covered if reconstructed geometry lies within a specific radius; otherwise, an uncovered positive voxel is counted as a false negative. ComplIoU factors as
\begin{equation}
\mathrm{IoU_c} \;=\; \underbrace{\tfrac{\mathrm{TP}}{\mathrm{TP}+\mathrm{FP}+\mathrm{FN_{cov}}}}_{L\ \text{(labeling)}}\,\times\,\underbrace{\tfrac{\mathrm{TP}+\mathrm{FP}+\mathrm{FN_{cov}}}{N}}_{\tilde{C}\ \text{(coverage)}}\,\times\,\underbrace{\tfrac{N}{N+\mathrm{FP_{off}}}}_{\tilde{P}\ \text{(placement)}},
\label{eq:factor}
\end{equation}
where $N=\mathrm{TP}+\mathrm{FP}+\mathrm{FN_{cov}}+\mathrm{FN_{unc}}$, $\mathrm{FN_{cov}}$ denotes mislabeled covered positive voxels, $\mathrm{FN_{unc}}$ unreconstructed positive voxels, and $\mathrm{FP_{off}}$ map voxels labeled positive that lie beyond the coverage radius of $S^{*}$. Thus, $L$ measures labeling quality on covered surface voxels, while $\tilde{C}$ and $\tilde{P}$ capture class-aware coverage and placement, respectively.
Because $L$ is computed on each map's covered subset, a map reconstructing only easier regions can attain a high $L$, so it should be interpreted with $\tilde{C}$ when comparing geometry sources. 
We also report geometric precision, the fraction of map voxels within the coverage radius of $S^{*}$, and AUC.

\begin{table}[t]
\centering
\caption{Q1: 3D Semantic Map Quality under Ground Truth Geometry}
\label{tab:big}
\setlength{\tabcolsep}{1.8pt}
\scalebox{0.8}{
\begin{tabular}{lccccc}
\toprule
 & Replica & ScanNet (19) & ScanNet200 & TartanAir & UniParks\\
Method & Compl. & mIoU / mAcc & mIoU / mAcc & Compl. / AUC & Compl. / AUC\\
\midrule
RayFronts~\cite{rayfronts} & 51.2 & 48.7 / 69.7 & 27.4 / 38.7 & 68.8 / 0.747 & 37.2 / 0.840\\
RADSeg~\cite{radseg} & 63.1 & 55.4 / 74.2 & 34.2 / 45.9 & 67.9 / 0.743 & 50.0 / 0.912\\
\midrule
OTAS~\cite{otas} & 37.2 & 32.3 / 52.3 & 15.5 / 24.1 & 64.3 / 0.765 & 43.1 / 0.875\\
ConceptFusion~\cite{conceptfusion} & 47.3 & 30.6 / 50.0 & 19.2 / 28.5 & 61.3 / 0.538 & 36.2 / 0.747\\
OpenFusion~\cite{openfusion} & 54.1 & 50.1 / 58.5 & 24.8 / 29.8 & 64.2 / 0.683 & 38.2 / 0.764\\
OVO-SLAM~\cite{ovoslam} & 50.4 & 35.7 / 46.7 & 23.7 / 33.6 & -- & 16.6 / 0.730\\
\midrule
OpenScene~\cite{openscene} & 57.0 & 50.9 / 67.4 & 18.0 / 24.3 & -- & 49.9 / 0.896\\
\midrule
LatentAM~\cite{latentam} & 28.0 & 9.7 / 22.6 & 3.1 / 6.5 & -- & 24.8 / 0.550\\
EmbodiedSplat~\cite{embodiedsplat}\textsuperscript{a} & -- & 56.8 / 72.4 & 18.0 / 24.2 & -- & --\\
LESV~\cite{lesv} & -- & 53.2 / 70.4 & 30.7 / 42.4 & -- & --\\
\midrule
Ours (DINO+CLIP) & 48.6 & 32.8 / 53.2 & 17.1 / 25.3 & 67.3 / \textbf{0.815} & 39.5 / 0.871\\
Ours (RADIO) & \textbf{69.2} & \textbf{59.7 / 76.6} & \textbf{36.1 / 46.7} & \textbf{69.0} / 0.798 & \textbf{50.9 / 0.921}\\
\bottomrule
\multicolumn{6}{l}{\scriptsize Compl.: ComplIoU (\%). \textsuperscript{a}Trained on ScanNet.}\\
\multicolumn{6}{l}{\scriptsize ``--'' denotes a non-open-source method or one requiring substantial modification for reasonable results.}
\end{tabular}}
\vspace{-1.2em}
\end{table}

\noindent\textbf{Baselines.}
Every baseline receives the same frames, ground-truth poses, and depth, uses its own feature extractor, mapping back end, and text encoder, and is evaluated per point on ScanNet and on reference voxels elsewhere.
We group the baselines by how they attach features to the map.

\emph{1) Dense Per-pixel Fusion:} RayFronts~\cite{rayfronts,naclip} and RADSeg~\cite{radseg} fuse per-pixel features into voxels. 

\emph{2) Region-Level Fusion:} OTAS~\cite{otas} pools MaskCLIP~\cite{maskclip} features over DINOv2~\cite{dinov2} segments, ConceptFusion~\cite{conceptfusion} fuses SAM-mask CLIP features, OpenFusion~\cite{openfusion} attaches SEEM region embeddings to a TSDF map, and OVO-SLAM~\cite{ovoslam} maintains object-level CLIP descriptors.

\emph{3) Fusion onto Given Geometry:} OpenScene~\cite{openscene} is evaluated in its training-free 2D-fusion form, which fuses OpenSeg features (trained on COCO) onto the ground-truth mesh. Its trained 3D network is omitted.

\emph{4) Gaussian and Language Field Representations:} LatentAM~\cite{latentam} builds a Gaussian feature map with a learned latent dictionary over SAM-proposal CLIP embeddings. EmbodiedSplat~\cite{embodiedsplat} is a feed-forward semantic 3DGS network trained on ScanNet. LESV~\cite{lesv} optimizes a language field per scene, for which we report its published numbers.  

We evaluate two variants of SAGE-Map: \emph{Ours (DINO+CLIP)} segments with ViT-Up-upsampled~\cite{vitup} DINOv3 ViT-S+/16~\cite{dinov3} features and decodes CLIP ViT-B/16~\cite{clip} with residual-free ClearCLIP~\cite{clearclip}. \emph{Ours (RADIO)} is the C-RADIO v3-B~\cite{radio} configuration of Sec.~\ref{sec:sem}.

\noindent\textbf{Setup.} We use one core configuration throughout: 30 PCA components; $K{=}100$ segments; feature blend weight $\beta{=}0.7$; diffusion with $\tau{=}0.1$, radius $2.5\times$ the voxel size. Parameters were tuned on Replica
and unchanged elsewhere.

\begin{table}[t]
\centering
\caption{Q1: Semantic Module Ablation on TartanAir Vegetation}
\label{tab:abl}
\scalebox{0.8}{
\begin{tabular}{lcc}
\toprule
Configuration & IoU@0.5 & AUC \\
\midrule
\multicolumn{3}{l}{\emph{DINO+CLIP variant}}\\
OTAS (DINOv2 + MaskCLIP), $K{=}30$~\cite{otas} & 60.4$\pm$14.2 & 0.764$\pm$0.063\\
\quad DINOv2 $\to$ DINOv3 ViT-Up segments & 62.3$\pm$13.5 & 0.794$\pm$0.055\\
\quad + ClearCLIP decoding & 65.8$\pm$11.2 & 0.766$\pm$0.058\\
\quad + prompt templates & 65.7$\pm$11.1 & 0.774$\pm$0.051\\
\quad + query-time diffusion & 66.5$\pm$10.8 & 0.802$\pm$0.047\\
\quad + $K{=}100$ = Ours (DINO+CLIP) & \textbf{67.1$\pm$10.4} & \textbf{0.815$\pm$0.051}\\
\midrule
\multicolumn{3}{l}{\emph{RADIO variant (single pass, $K{=}100$)}}\\
Dense per-pixel fusion (RADSeg features, single pass) & 65.9$\pm$11.1 & 0.753$\pm$0.056\\
\quad + segment pooling & 66.4$\pm$10.5 & 0.765$\pm$0.058\\
\quad + feature blending & 66.6$\pm$10.3 & 0.765$\pm$0.064\\
\quad + query-time diffusion = Ours (RADIO) & \textbf{66.7$\pm$10.0} & \textbf{0.799$\pm$0.050}\\
\bottomrule
\multicolumn{3}{l}{\scriptsize Mean$\pm$std over 11 trajectories.}
\end{tabular}}
\vspace{-1.2em}
\end{table}

\noindent\textbf{Indoor Results.}
As shown in Table~\ref{tab:big} and Fig.~\ref{fig:qual}, on Replica, \textit{Ours (RADIO)} achieves higher ComplIoU than the maps built using RayFronts and RADSeg dense features. On ScanNet, it surpasses RayFronts and the strongest per-scene optimized method (LESV), and exceeds the ScanNet-trained EmbodiedSplat by 3 and 18 points on the 19- and 200-class vocabularies. With the same encoder, segment pooling with feature blending improves over dense fusion by 4 points on 19 classes and by 2 on 200 classes.

\noindent\textbf{Outdoor Results.}
Per-voxel feature maps perform strongly on TartanAir, with \textit{Ours (RADIO)} achieving the highest ComplIoU and \textit{Ours (DINO+CLIP)} the highest AUC. On UniParks, \textit{Ours (RADIO)} likewise leads both metrics. In contrast, OVO-SLAM and LatentAM are omitted from the TartanAir results due to very low coverage in unstructured vegetation ($\tilde C\le18\%$) and excessive GPU memory requirements for per-scene Gaussian, respectively.

\noindent\textbf{Ablation.} Table~\ref{tab:abl} traces the gains of each component. For DINO+CLIP, ClearCLIP improves fixed-threshold IoU but lowers AUC, while template averaging and query-time diffusion recover ranking quality. Increasing $K$ from 30 to 100 adds 0.6 IoU on TartanAir and 5--6 ComplIoU points on Replica, saturating by $K{=}200$, showing sensitivity to the number of clusters. For RADIO, $K$ and template averaging have little effect once feature blending is present. The same blending does not improve DINO+CLIP because its per-pixel CLIP features are coarser than its segments.

As shown in the last two columns of Fig.~\ref{fig:qual}, query-time diffusion reduces segmentation noise and produces a cleaner semantic map. It also improves RayFronts and RADSeg features by 2.1 and 0.9 IoU, respectively. Together with the modest cost of segment pooling (${\sim}3.5$\,ms per frame and fewer FLOPs than RADSeg's windowed protocol), these results show that the post-encoder operations provide lightweight improvements across different encoders.

\begin{figure}[t]
  \centering
  \includegraphics[width=\columnwidth]{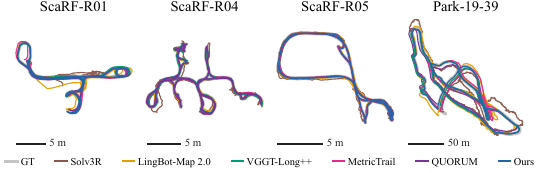}
  \vspace{-1.8em}
  \caption{Q2\&Q3: \textbf{Top-Down Visualization of Trajectories on the ScaRF and UniParks Dataset.} Our system is based on a mono--inertial OpenVINS front-end with our semantic loop closure. The other methods are RGB-only.}
  \label{fig:scarfds}
\end{figure}

\begin{table}[t]
\centering
\caption{Q2\&Q3: Trajectory Performance on ScaRF and UniParks}
\label{tab:scarfds}
\setlength{\tabcolsep}{2.2pt}
\scalebox{0.78}{
\begin{tabular}{lcccccc}
\toprule
Source & ScaRF-R01 & ScaRF-R04 & ScaRF-R05 & Park-19-39 & $T$ (\%) & Mem.\\
\midrule
Solv3R~\cite{solv3r} & 5.18 / 40.0 & 0.313 / 13.4 & 0.182 / 9.8 & 7.66 / 70.4 & 108 & 18 / 37\\
LingBot-Map 2.0~\cite{lingbot2}\textsuperscript{a} & 0.606 / 14.3 & 0.159 / 6.3 & 0.107 / 3.5 & 5.80 / 32.4 & \textbf{6} & 4 / 14\\
VGGT-Long++~\cite{vggtlongpp} & 0.182 / 5.6 & 0.125 / 3.4 & 0.048 / 2.2 & 2.66 / 8.8 & 56 & 12 / 33\\
MetricTrail~\cite{metrictrail} & 0.376 / 4.4 & 0.159 / 2.2 & 0.046 / 1.5 & 4.61 / 12.3 & 74 & 8 / 13\\
QUORUM~\cite{quorum} & 0.180 / 4.6 & 0.060 / \textbf{1.4} & 0.042 / 1.4 & 4.67 / 9.2 & 410 & 43 / 68\\
OpenVINS (O)~\cite{openvins} & 0.149 / 1.7 & 0.164 / 1.9 & 0.078 / 1.4 & 1.84 / \textbf{4.9} & 53 & 30 / 14\\
O+DBoW~\cite{dbow2} & 0.104 / \textbf{1.5} & 0.114 / 1.5 & 0.101 / 1.4 & 1.84 / \textbf{4.9} & 87 & 30 / 14\\
O+AnyLoc-GeM~\cite{anyloc} & \textbf{0.052} / 1.6 & \textbf{0.056} / 1.8 & 0.039 / \textbf{1.2} & 0.719 / 5.0 & 80 & 30 / 14\\
O+AnyLoc-VLAD~\cite{anyloc} & \textbf{0.052} / 1.6 & 0.057 / 1.8 & \textbf{0.038} / \textbf{1.2} & 0.713 / \textbf{4.9} & 90 & 30 / 14\\
\textbf{SAGE-Map (Ours)} & \textbf{0.052} / 1.6 & 0.060 / 1.8 & 0.039 / \textbf{1.2} & \textbf{0.710} / \textbf{4.9} & 55 & 30 / 14\\
\bottomrule
\multicolumn{7}{l}{\scriptsize ATE (m) / RPE@1\,s (cm); OpenVINS rows SE(3)-aligned, RGB-only rows Sim(3)-aligned.}\\
\multicolumn{7}{l}{\scriptsize $T$: Mapping time (\% of UniParks sequence duration; 100 = real time); Mem: host/GPU GB.}\\
\multicolumn{7}{l}{\scriptsize OpenVINS rows: OpenVINS + ScaRF + loop closure; ours reuses the mapper's RADIO features.}\\
\multicolumn{7}{l}{\scriptsize \textsuperscript{a}Only its streaming checkpoint is released.}
\end{tabular}}
\vspace{-1.2em}
\end{table}

\subsection*{Q2: Effect of Geometry on Semantic Map Quality}
\label{sec:q2}
To assess how geometry affects semantic map quality, we first compare 3D dense mapping methods by trajectory accuracy on three ScaRF sequences and one UniParks sequence, then evaluate their semantic maps using ComplIoU with our semantic module on five daytime TartanAir V2 Gascola sequences. Each method uses its best applicable configuration, including intrinsics, frame rate, sky masking, and confidence filtering. Trajectories from RGB-only methods are Sim(3)-aligned to the reference. All maps and $S^{*}$ use 0.5\,m voxels, and the coverage radius equals the voxel size.

\noindent\textbf{Trajectory Accuracy.} Some methods are competitive indoors but generally exhibit larger errors outdoors (Fig.~\ref{fig:scarfds}, Table~\ref{tab:scarfds}). The tightly coupled method, QUORUM, has 5$\times$ higher ATE outdoors, uses 2$\times$ the memory, and is the slowest, on an RTX PRO 6000 GPU. Our SAGE-Map achieves low trajectory error on all sequences, showing the benefits of decoupling pose estimation from dense mapping for consistent trajectory accuracy across environments.

\noindent\textbf{Semantic Map Quality.} As shown in Table~\ref{tab:protocol}, SAGE-Map achieves the highest geometric precision (92.3\%) among the estimated geometry sources. With the same semantic module, it also achieves the best semantic map quality among them, owing to its highest coverage $\tilde{C}$ and placement $\tilde{P}$ scores. Its highest AUC indicates better discrimination between positive and negative voxels. In contrast, QUORUM has the lowest geometric precision and $\tilde{P}$, yet the highest labeling score $L$. Since $L$ is evaluated only on the reference voxels each map covers, this reflects labeling of easier regions: on the 19\% of $S^{*}$ that QUORUM covers, the ground-truth-geometry map achieves a higher labeling score (84.9\%) than its overall 81.5\%. Even ground-truth geometry does not reach full coverage due to sparse feature-grid sampling. Thus, with the same semantic module, dense mapping must cover the scene extensively and accurately for better semantic map quality.

\begin{table}[t]
\centering
\caption{Q2: 3D Semantic Map Quality across Geometry Sources}
\label{tab:protocol}
\setlength{\tabcolsep}{3.4pt}
\scalebox{0.8}{
\begin{tabular}{lcccccc}
\toprule
Geometry & Prec. & $L$ & $\tilde{C}$ & $\tilde{P}$ & AUC & \textbf{Compl.}\\
\midrule
Ground Truth & 99.8 & 81.5 & 62.8 & 99.9 & 0.795 & 51.2\\
\midrule
Solv3R~\cite{solv3r} & 51.0 & 66.6 & 9.9 & 92.8 & 0.715 & 6.3\\
LingBot-Map 2.0~\cite{lingbot2} & 71.6 & 69.7 & 16.6 & 94.2 & 0.790 & 11.1\\
VGGT-Long++~\cite{vggtlongpp} & 51.0 & 69.2 & 14.6 & 89.0 & 0.725 & 9.0\\
MetricTrail~\cite{metrictrail} & 62.1 & 77.6 & 25.6 & 87.4 & 0.776 & 17.4\\
QUORUM~\cite{quorum} & 35.2 & \textbf{83.0} & 22.1 & 71.2 & 0.763 & 13.1\\
\textbf{SAGE-Map (Ours)} & \textbf{92.3} & 73.5 & \textbf{25.8} & \textbf{98.3} & \textbf{0.809} & \textbf{18.7}\\
\bottomrule
\multicolumn{7}{l}{\scriptsize Mean over five trajectories on TartanAir v2 Gascola.}
\end{tabular}}
\vspace{-1.2em}
\end{table}

\begin{figure}[t]
  \centering
  \includegraphics[width=\columnwidth]{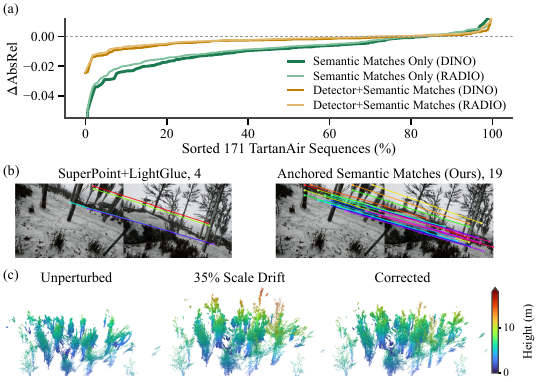}
  \vspace{-1.8em}
  \caption{Q3: \textbf{Semantic Matches for Depth Scale Correction on TartanAir.} (a) Per-sequence AbsRel change relative to the run without semantic matches under pose drift. (b) Detector and semantic matches on a SeasonsForest Winter frame pair. (c) Reconstructions with unperturbed poses, 35\% scale drift, and semantic-match correction; color encodes height.}
  \label{fig:exchange}
  \vspace{-1.2em}
\end{figure}

\subsection*{Q3: Exchanges Improve Depth Scale and Loop Closure}
\label{sec:q3}
\noindent\textbf{Depth Scale.}
We test whether the semantic--geometric exchange improves depth-scale correction under pose drift. We synthesize monocular-style drift by compounding perturbed ground-truth pose increments $\delta\bm{T}_k$,
\begin{equation}
\tilde{\bm{T}}_k=\tilde{\bm{T}}_{k-1}\,\delta\tilde{\bm{T}}_k,~
\delta\tilde{\bm{t}}_k=e^{\sigma_k}\,\delta\bm{t}_k,~
\sigma_k=\tfrac{k}{N}\ln 1.35+w_k,
\label{eq:drift}
\end{equation}
with scale random walk $w_k=\sum_{i\le k}\eta_i$, $\eta_i\sim\mathcal{N}(0,\sigma_s^2\Delta t_i)$, and yaw-dominant rotational noise $\bm{R}(\bm{\epsilon}_k)$, where $\bm{\epsilon}_k\sim\mathcal{N}\big(\bm{0},\,\mathrm{diag}(\sigma_{\mathrm{y}}^2,\sigma_{\mathrm{rp}}^2,\sigma_{\mathrm{rp}}^2)\,\Delta t_k\big)$ in a gravity-aligned frame ($\sigma_s{=}0.008$, $\sigma_{\mathrm{y}}{=}0.25^\circ$, $\sigma_{\mathrm{rp}}{=}0.05^\circ$ per $\sqrt{\mathrm{s}}$). We evaluate depth AbsRel on all 171 sequences from nine TartanAir environments at \textit{Easy} and \textit{Hard} levels, using gates $\tau_o{=}0.10$, $\tau_c{=}0.65$, and $\tau_d{=}0.10$ with a 3-cell distinctiveness window.

Figure~\ref{fig:exchange}a shows that the exchange reduces AbsRel on around 80\% of sequences, whether used alone or with detector matches. On the challenging SeasonsForest Winter example in Fig.~\ref{fig:exchange}b, the detector-based matcher finds only four matches, while our exchange provides substantially more. Under scale drift, the trees become stretched; our semantic correspondences correct the depth scale and recover their geometry toward the unperturbed reconstruction (Fig.~\ref{fig:exchange}c).

Ablations indicate that the gain comes from the geometric prior rather than stronger models. Replacing DINOv3-S with C-RADIO~v3-B changes the median gain by less than 0.001, while none of twenty alternative matcher configurations~\cite{vismatch}, spanning sparse, semi-dense, and dense matching, reproduces our depth-scale recovery on the sequence. Thus, the pose and depth prior used to generate the proposals, rather than feature choice or match density, is the main source of the correction.

The exchange is most useful when detector matches are weak. With accurate poses, the exchange remains within 0.004 AbsRel of the baseline, although using proposals alone can degrade performance on well-textured scenes. Gains also diminish on \textit{Hard} sequences and under systematic depth-scale bias, reflecting the dependence of the proposals on accurate pose and depth priors.

\begin{figure}[t]
  \centering
  \includegraphics[width=\columnwidth]{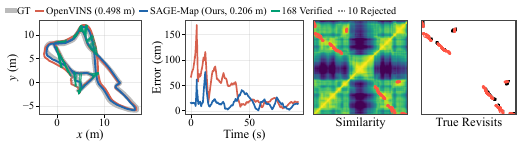}
  \vspace{-1.8em}
  \caption{Q3: \textbf{Semantic Loop-Closure Performance on MH\_05.} Left to right: trajectories; position error; keyframe-descriptor similarity; and ground-truth revisits with proposals (red) concentrated in true-revisit blocks.}
  \label{fig:loops}
\end{figure}

\begin{table}[t]
\centering
\caption{Q3: Loop-Closure Performance on EuRoC}
\label{tab:loop}
\setlength{\tabcolsep}{1.6pt}
\scalebox{0.8}{
\begin{tabular}{lcccccc}
\toprule
Method & MH\_01 & MH\_02 & MH\_03 & MH\_04 & MH\_05 & Loops\\
\midrule
OpenVINS (O) & 0.112 / 4.1 & 0.310 / 9.1 & 0.138 / 6.4 & 0.194 / 6.1 & 0.496 / 18.9 & --\\
O+DBoW & 0.112 / 4.1 & 0.310 / 9.1 & 0.127 / 6.6 & 0.109 / 6.2 & 0.525 / 18.7 & 39\\
O+AnyLoc-GeM & 0.092 / \textbf{3.6} & 0.136 / 5.3 & 0.078 / 4.6 & 0.095 / 5.1 & 0.221 / 13.7 & 913 / 942\\
O+AnyLoc-VLAD & 0.092 / \textbf{3.6} & \textbf{0.126} / \textbf{5.1} & 0.079 / 4.6 & 0.092 / \textbf{5.0} & 0.221 / 13.5 & 939 / 999\\
\textbf{SAGE-Map (Ours)} & \textbf{0.091} / \textbf{3.6} & 0.131 / 5.2 & \textbf{0.074} / \textbf{4.5} & \textbf{0.091} / 5.2 & \textbf{0.206} / \textbf{12.4} & 927 / 979\\
\bottomrule
\multicolumn{7}{l}{\scriptsize ATE (m) / RPE@1\,s (cm), SE(3)-aligned; Loops: verified / proposed by retrieval, all sequences.}
\end{tabular}}
\vspace{-1.2em}
\end{table}

\noindent\textbf{Loop Closure.}
We test whether reusing semantic features improves loop closure. We compare OpenVINS~\cite{openvins} odometry with DBoW~\cite{dbow2} and AnyLoc~\cite{anyloc} retrieval using DINOv2-G with GeM or 32-word VLAD vocabulary fitted per sequence. AnyLoc and ours share the same verification and pose graph, with $k{=}3$, $\tau_t{=}30$\,s and ${\ge}20$ PnP inliers.

On EuRoC-MH, where DBoW finds no loops on MH\_01/02 or degrades MH\_05 (Table~\ref{tab:loop}, Fig.~\ref{fig:loops}), our semantic feature proposals pass geometric verification at 78--100\% and reduce ATE and RPE on every sequence.
AnyLoc's ATE is within 5\,mm of ours on MH\_01--MH\_04 and 15\,mm higher on MH\_05, and it requires an additional 32\,ms ViT-G pass per keyframe, whereas our reused features achieve comparable accuracy with no additional encoder. On the newer ScaRF dataset, our loop closure more than halves DBoW's ATE. On UniParks, it also reduces ATE, while preserving RPE and matching AnyLoc on both (Table~\ref{tab:scarfds}). Overall, proposal--verification improves trajectories when reliable loops are found while preventing bad proposals from degrading them.

\section{Embedded Deployment}
\begin{figure}[t]
  \centering
  \includegraphics[width=\columnwidth]{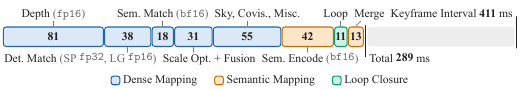}
  \vspace{-1.8em}
  \caption{\textbf{Per-keyframe Processing Time (ms) on a Jetson AGX Thor.}  
  Median of three runs over 1656 keyframes, VIO running concurrently.}
  \label{fig:thor}
  \vspace{-1.2em}
\end{figure}

We deploy SAGE-Map on an NVIDIA Jetson AGX Thor, with DA3 and SuperPoint (SP)--LightGlue (LG) exported to TensorRT. On an ${\sim}850$\,m UniParks sequence, SAGE-Map processes frames in 71\% of the sequence duration, using an average of 30\% CPU, 35\,GB peak memory, and drawing 33\,W GPU with 72\,W board power. Fig.~\ref{fig:thor} reports the per-frame runtime breakdown, demonstrating the feasibility of running the complete system on an embedded platform.

\section{Conclusion}
We presented a training-free, decoupled system for large-scale open-vocabulary 3D mapping that combines mature geometric estimation with generalizable foundation models. To enable cross-stage information exchange without jointly coupling the estimators, we introduced proposal--verification to reuse semantic features for depth-scale correction and loop closure. Experiments showed competitive or improved 3D semantic map quality across indoor and outdoor benchmarks, recovery of depth accuracy under pose drift, and reduced trajectory error. Completion-aware IoU further showed how semantic map quality depends on labeling, reconstruction coverage, and placement accuracy. Together, these results demonstrate that decoupled composition can achieve accurate geometry, generalizable semantics, and information exchange in a single mapping system.


\noindent\textbf{Limitations and Future Work.}
As with other training-free approaches, our decoupled system requires substantial engineering, such as parameter and system configuration, camera calibration, and VIO initialization. Furthermore, its depth estimation and semantic segmentation capabilities are bounded by the underlying foundation models. As stronger foundation models emerge, it is anticipated that the performance of this kind of approach can improve and that some of this engineering effort will become unnecessary, although careful integration and division of responsibilities among components will likely remain important. More fundamentally, whether the explicit dense semantic maps are beneficial for downstream tasks remains an open question. Future work will investigate how robots can better exploit these maps for downstream decision-making and task execution.

\noindent\textbf{Acknowledgment.} We thank Mengyuan Yin for assistance with dataset curation. Claude Fable~5.1 assisted with coding, including figure-rendering scripts, preparing \LaTeX{} tables, and reshaping the focus of an early version of the manuscript that was substantially revised by the authors.

\bibliographystyle{IEEEtran}
\bibliography{IEEEabrv,refs}

\end{document}